\documentclass[conference]{IEEEtran}
\IEEEoverridecommandlockouts
\usepackage{amsmath,amssymb}
\usepackage{booktabs}
\usepackage{multirow}
\usepackage{algorithm}
\usepackage{algpseudocode}
\usepackage{cite}
\usepackage{url}

\newcommand{\clip}{\operatorname{clip}}
\title{Privacy-Preserving Adaptive-Regularized Federated Latent
Factorization of Tensors for Large-Scale Dynamic Weighted Directed Networks}

\author{
\IEEEauthorblockN{
1\textsuperscript{st} Yaqian Zhan%
\thanks{This work was supported by the Fundamental and Interdisciplinary
Disciplines Breakthrough Plan of the Ministry of Education of China under
Grant JYB2025XDXM701, the New Chongqing Youth Innovation Talent Project
under Grant CSTB2024NSCQ-QCXMX0035, and the National Natural Science
Foundation of China under Grant 62576289.}%
\thanks{Corresponding author: Yaqian Zhan,
\protect\url{zyq000451@email.swu.edu.cn}.}
}
\IEEEauthorblockA{
\textit{College of Computer and}\\
\textit{Information Science}\\
\textit{Southwest University}\\
Chongqing, China\\
zyq000451@email.swu.edu.cn
}
\and
\IEEEauthorblockN{2\textsuperscript{nd} Jialan He}
\IEEEauthorblockA{
\textit{College of Computer and}\\
\textit{Information Science}\\
\textit{Southwest University}\\
Chongqing, China\\
nihhu2020@email.swu.edu.cn
}
\and
\IEEEauthorblockN{3\textsuperscript{rd} Tianzhu Chen}
\IEEEauthorblockA{
\textit{College of Computer and}\\
\textit{Information Science}\\
\textit{Southwest University}\\
Chongqing, China\\
chen56@email.swu.edu.cn
}
}

\begin{document}

\maketitle

\begin{abstract}
Large-scale dynamic weighted directed networks (DWDNs) encode time-varying interactions in recommender systems, Web services, and online social networks. Latent factorization of tensors (LFT) represents a DWDN as a high-dimensional incomplete tensor and recovers its latent structure through low-rank factors. Conventional LFT requires distributed interaction data to be collected centrally, which can expose private information. Federated learning (FL) provides an alternative by keeping raw data with their owners and coordinating only model updates. Federated LFT applies this paradigm by retaining local factors at clients while coordinating shared factors through a server. However, its uniform regularization coefficient does not account for differences in the amount of training data supporting individual factors. We therefore propose adaptive-regularized federated latent factorization of tensors (AR-FedLFT). AR-FedLFT retains the basic federated LFT architecture and replaces uniform regularization with bounded, data-density-aware penalties. Factors supported by fewer observations receive stronger regularization, while clipping prevents excessive shrinkage. In reported comparisons on Yelp, CDs, Network6a, and Network7a, AR-FedLFT obtains lower RMSE and MAE values than seven representative federated recommendation baselines on all four datasets. These results indicate that AR-FedLFT is a competitive, low-overhead approach to privacy-oriented representation learning in large-scale DWDNs.
\end{abstract}

\begin{IEEEkeywords}
Adaptive regularization, dynamic weighted directed network, federated learning, latent factorization of tensors, privacy-preserving representation learning
\end{IEEEkeywords}

\section{Introduction}
Large-scale DWDNs arise in recommender systems, Web services, transportation networks, and online social systems \cite{wu2026non,Wu2021Deep,wu2026multimetric,yu2026federated}. In mobility applications, temporal observations support prediction of personal locations and indoor waypoints \cite{li2019individualgroup,li2020staypoint,huang2023deepwe}, as well as forecasting of human motion \cite{ji2025behavior,pan2025motion}. A DWDN records weighted interactions between two entity sets over successive time intervals. Its link direction, interaction strength, and temporal position jointly describe how the underlying system evolves. Most interaction data are unavailable at any given interval, making the resulting tensor both high dimensional and incomplete \cite{wu2022l1,xiang2020controllability,luo2021adjusting,luo2020temporal}. Predicting unknown links is therefore important for recommendation, service-quality estimation, and dynamic-network analysis. The available links contain structural and temporal information that supports this prediction task. Recent LFT models use nonlinear factorization, data-characteristic-aware learning, and graph regularization to recover such information from dynamic data \cite{luo2023neulft,wu2022data,che2023tensor}.

LFT represents a DWDN as a third-order tensor and approximates its available entries with low-rank latent factors \cite{wu2025outlier,you2025disentangle,yang2025hybrid,xu2025recursion,qin2026robust,lan2026cm,hu2025advancing,lin2025ncsac,liu2025scalable,li2025knowledge,li2025searching,qiao2025identifying,wu2025from,Wu2021Robust,wang2024mini,xinluo101016jinffus202208031,xinluo101016jneucom201707033,xinluo101109tbdata20202988778,xinluo101109tsc20263697552,xinluo1011453717069,xinluo101109tsmc20203002762}. Unlike matrix models that process snapshots independently, LFT jointly models source entities, destination entities, and time \cite{he2026bit,wang2026advanced,yang2024adaptive,yang2025concept,wu2026schemarag,he2026survey}. This structure preserves relationships across successive snapshots without constructing a complete tensor. Each observed interaction updates one factor from every mode, allowing the three representations to be learned jointly. However, the data supporting different factors can be highly unbalanced. Popular entities may occur in many training entries, whereas long-tail entities may have only limited data. Their factors consequently receive different amounts of supervision during optimization. Applying the same regularization coefficient to both groups overlooks this imbalance and can make factors with limited support more sensitive to overfitting.

Traditional LFT also assumes that all interaction data can be collected by a central learner. Such collection is often undesirable because network links may reveal preferences, behavior, or operational conditions. Federated learning provides an alternative in which clients retain raw data and exchange model updates for collaborative training. It reduces direct data centralization while preserving collaborative parameter learning across data owners. Recent surveys identify privacy exposure, statistical heterogeneity, personalization, and communication cost as central challenges in federated systems and federated recommendation \cite{chronis2024survey,priyanka2026federated}. Retaining raw data locally reduces direct disclosure, but it does not by itself provide a formal privacy guarantee.

Recent federated recommendation methods address these challenges from several directions. FedPerGNN learns personalized graph representations, LightFR reduces the cost of large-scale recommendation, and PFedRec introduces dual personalization \cite{zhang2023lightfr,zhang2023dual}. RFRec improves robustness through regularized learning, while FedRec+ accounts for client heterogeneity during aggregation \cite{liu2024rfrec,wang2023fedrecplus}. These developments demonstrate the value of federated personalization and robust optimization. Most of these methods, however, focus on static user--item matrices or graph structures rather than dynamic three-mode interaction tensors. Their parameter-sharing designs therefore do not directly capture dependencies among source, destination, and temporal entities.

Federated tensor factorization extends collaborative learning to distributed multidimensional data. Personalized federated tensor models have been applied to heterogeneous IoT service data, while FLFT directly represents large-scale DWDNs in a federated setting \cite{he2026modularized,wu2026flft,luo2025novel}. In FLFT, clients retain local interactions and source factors, while a server coordinates destination and temporal factors. This partition preserves the tensor structure without transferring raw interaction records. The model nevertheless applies the same per-update regularization coefficient to every factor, regardless of its supporting data volume. A coefficient suitable for frequently observed factors may provide insufficient control for factors learned from limited evidence. This mismatch between uniform regularization and unequal data density motivates AR-FedLFT.

To address this limitation, we propose AR-FedLFT. The method maps training-data counts to bounded factor-specific coefficients and applies them during local and shared-factor updates. This design strengthens regularization for factors with limited support while preventing excessive shrinkage. The main contributions are as follows:
\begin{itemize}
\item We propose AR-FedLFT, a federated tensor factorization model with bounded adaptive regularization coefficients determined by training-data density.
\item We integrate these penalties into client and server updates without adding transmitted latent parameters or changing the asymptotic training cost.
\item We evaluate AR-FedLFT on four DWDNs. Its reported RMSE and MAE values are lower than those of seven baselines, while an ablation study identifies the effect of the adaptive regularization mechanism.
\end{itemize}

\section{Related Work}
Visibility-graph methods encode temporal observations as graph structure for time-series forecasting, including construction cost and carbon price prediction \cite{mao2019timeseries,mao2019construction,mao2021construction,mao2023simvgnets,mao2023visibilityattention}.

\subsection{Latent Factorization of Tensors}
LFT learns three low-rank factor matrices whose product approximates the available entries of a dynamic interaction tensor. Recent studies extend this structure through nonlinear CP mappings, data-characteristic-aware objectives, and joint sparse--graph regularization \cite{luo2023neulft,wu2022data,che2023tensor,han2026tracehg,chen2025enhancing,gou2025multi,li2025neural,wu2025learning,wang2025convolution,liao2025proximal,bi2025discovering,liao2025novel,han2025sgd,tang2025auto,lin2025neural,yang2025fmvpci,xinluo101109jas2024124977,xinluo101109tnse20223206802,xinluo101109tnsm20263748838,xinluo1011453719295,xinluo101016jneucom2024127447,xinluo101109tip20223155949}. Nonlinear mappings increase representational capacity beyond a purely multilinear predictor. Data-aware objectives adapt optimization to observed interaction properties, while graph terms encourage related entities to have compatible representations. These approaches improve the ability of tensor models to capture nonlinear structure, adapt to dataset characteristics, or exploit relational smoothness \cite{zeng2025novel,li2026novel,wang2026graph,he2026tensor,he2026adaptive,liu2025adaptive,lyu2025genetic,hu2025comprehensive,yang2025intelligent,lyu2025dynamic,chen2025adaptive,wu2021instance,xinluo101109tsmc20263743575,xinluo101109ton20263731274,xinluo101109tsmc20192930525,xinluo101109tits20243486529,xinluo101109tkde20203033324,xinluo101109tsc20243486171,xinluo101109tsc20202988760,xinluo101109tsmc20263678292}. Their optimization remains centralized, so the learner must access the complete collection of training data.

Data density affects the reliability of every latent factor. Factors associated with abundant data receive repeated corrective signals, whereas factors with limited support are estimated from weaker evidence. Uniform regularization ignores this difference and imposes the same per-update shrinkage across all entities and modes. Existing data-aware objectives motivate nonuniform control, but they do not define bounded coefficients for all three factor modes in a federated client--server process. AR-FedLFT addresses this narrower gap by converting training-data counts into clipped penalties for local and shared factors. Clipping limits excessive shrinkage when an entity has very few observations. The method changes regularization rather than the CP predictor or learning rate.

\subsection{Federated Learning}
Federated learning trains models from distributed data while allowing each participant to retain its raw records. Recent surveys emphasize that this architecture reduces centralized data collection but still faces statistical heterogeneity, update leakage, communication overhead, and uneven client participation \cite{Wu2024Prediction,gao2025federated,ma2025review}. These issues are especially important in recommendation because each client may possess a small, highly personalized, and non-identically distributed interaction history. Consequently, global coordination must preserve shared knowledge without erasing client-specific information.

Recent federated recommenders increasingly combine personalization with efficiency and robustness. FedPerGNN coordinates graph-based personalization, LightFR uses compact binary representations, and PFedRec separates global and local preference components \cite{wu2022fedpergnn,zhang2023lightfr,zhang2023dual}. RFRec introduces robust regularized learning, whereas FedRec+ adjusts aggregation to heterogeneous client contributions \cite{liu2024rfrec,wang2023fedrecplus}. These methods address important matrix or graph recommendation settings. However, their representations do not explicitly model temporal interactions as a third tensor mode, which limits their direct use for evolving DWDNs.

Federated tensor methods provide a closer foundation for dynamic networks. Personalized federated tensor factorization models distributed IoT service data, while FLFT partitions local source factors from server-coordinated destination and temporal factors \cite{Wu2022Latent,wu2026flft}. This organization retains client-specific information and allows shared factors to learn across participants. AR-FedLFT retains this parameter partition and introduces data-density-aware regularization. Unlike adaptive optimizers, which modify step sizes from gradient histories, AR-FedLFT modifies only the factor penalties. It therefore targets unequal factor support without adding transmitted latent parameters or altering the underlying tensor predictor.

\section{The Proposed AR-FedLFT Model}
AR-FedLFT integrates LFT with FL to model distributed DWDN data without centralizing raw interactions. LFT supplies the CP-based tensor representation \cite{xu2025sampling,yu2025multi}, while FL organizes the latent factors into client-specific and server-coordinated parameters. Bounded coefficients derived from training-data density adapt the regularization applied to individual factors. This section formulates the prediction task, defines the adaptive coefficients, and presents the federated optimization process.

\subsection{Problem Formulation}
Let $\mathcal{X}\in\mathbb{R}^{I\times J\times K}$ be a high-dimensional incomplete interaction tensor, where $I$, $J$, and $K$ denote the numbers of source, destination, and temporal entities, respectively. Let $\Omega$ denote its available training entries. The data are partitioned by source entity, so client $i$ owns $\Omega_i=\{(i,j,k,x_{ijk})\}\subset\Omega$ and $\Omega=\bigcup_{i=1}^{I}\Omega_i$. With latent rank $R$, the CP predictor is
\begin{equation}
 \widehat{x}_{ijk}=\sum_{r=1}^{R}u_{ir}s_{jr}t_{kr},
 \label{eq:predictor}
\end{equation}
where $\mathbf{u}_i$, $\mathbf{s}_j$, and $\mathbf{t}_k\in\mathbb{R}^{R}$ are the corresponding latent factors. In AR-FedLFT, client $i$ stores its source factor $\mathbf{u}_i$, whereas the server coordinates the destination matrix $S=[\mathbf{s}_j]$ and temporal matrix $T=[\mathbf{t}_k]$. During training, the server distributes the required shared factors, and each client evaluates prediction errors from its local data. The client then updates $\mathbf{u}_i$ locally and communicates only the gradients associated with $S$ and $T$, rather than transferring the raw entries in $\Omega_i$.

To illustrate the limitation addressed by the adaptive mechanism, consider an instantaneous loss with uniform $\ell_2$ regularization:
\begin{equation}
 \ell_{ijk}^{\mathrm{uni}}=\frac{1}{2}(\widehat{x}_{ijk}-x_{ijk})^2+
 \frac{\lambda}{2}\left(\|\mathbf{u}_i\|_2^2+\|\mathbf{s}_j\|_2^2+\|\mathbf{t}_k\|_2^2\right).
 \label{eq:base}
\end{equation}
Equation~\eqref{eq:base} applies the same per-update coefficient to every factor, regardless of how much training data support it. Under unequal data density, this treatment cannot distinguish factors estimated from relatively little data from those supported by substantially more data.

\subsection{Data-Density-Aware Regularization}
For each mode, we count occurrences in the training set:
\begin{equation}
 \begin{aligned}
 d_i^U &= |\Omega_i|,\\
 d_j^S &= \sum_{(i,j',k)\in\Omega}\!\mathbb{I}[j'=j],\quad
 d_k^T = \sum_{(i,j,k')\in\Omega}\!\mathbb{I}[k'=k].
 \end{aligned}
\end{equation}
Client $i$ computes $d_i^U$ and its local destination and temporal count vectors from $\Omega_i$. It sends only these count statistics to the server, which sums the local vectors to obtain $d^S$ and $d^T$; the raw entries in $\Omega_i$ remain local. The server then evaluates the mode-wise means and multipliers. Each source multiplier $m_i^U$ is returned only to its owner, whereas the required destination and temporal multipliers are distributed with the corresponding rows of $S$ and $T$.
For mode $M\in\{U,S,T\}$, let $\mathcal{A}_M=\{q:d_q^M>0\}$ denote its active entities and define their mean count as $\bar d^M=|\mathcal{A}_M|^{-1}\sum_{q\in\mathcal{A}_M}d_q^M$. The multiplier for entity $q$ is
\begin{equation}
 m_q^M=\clip\!\left[\left(\frac{\bar d^M}{\max(1,d_q^M)}\right)^{\gamma},m_{\min},m_{\max}\right],
 \label{eq:multiplier}
\end{equation}
where $\clip(z,a,b)=\min\{b,\max\{a,z\}\}$. If $d_q^M<\bar d^M$, the ratio in Eq.~\eqref{eq:multiplier} exceeds one and assigns stronger shrinkage to a factor supported by relatively little training data. If $d_q^M\geq\bar d^M$, setting $m_{\min}=1$ retains the base coefficient instead of weakening regularization for well-supported factors. The upper bound $m_{\max}>1$ prevents weakly supported factors from receiving an arbitrarily large penalty, while the exponent $\gamma$ controls sensitivity to differences in data density. Thus, the effective coefficient is $\lambda_q^M=\lambda m_q^M$ and always lies in $[\lambda m_{\min},\lambda m_{\max}]$.

The adaptive loss replaces the shared penalty by entity-specific coefficients:
\begin{equation}
\begin{split}
 \ell_{ijk}^{\mathrm{AR}}=&\frac{1}{2}(\widehat{x}_{ijk}-x_{ijk})^2+\frac{\lambda}{2}\big(m_i^U\|\mathbf{u}_i\|_2^2\\
 &+m_j^S\|\mathbf{s}_j\|_2^2+m_k^T\|\mathbf{t}_k\|_2^2\big).
 \label{eq:adaptive}
\end{split}
\end{equation}
The three multiplier arrays are computed once from the aggregated count statistics and remain fixed during training. The mechanism therefore adapts regularization to the data distribution rather than to gradient history or communication round.

\subsection{Federated Optimization}
Let $e_{ijk}=\widehat{x}_{ijk}-x_{ijk}$. For latent dimension $r$, stochastic gradients are
\begin{align}
 \nabla_{u_{ir}}\ell&=e_{ijk}s_{jr}t_{kr}+\lambda m_i^Uu_{ir},\label{eq:gu}\\
 \nabla_{s_{jr}}\ell&=e_{ijk}u_{ir}t_{kr}+\lambda m_j^Ss_{jr},\label{eq:gs}\\
 \nabla_{t_{kr}}\ell&=e_{ijk}u_{ir}s_{jr}+\lambda m_k^Tt_{kr}.\label{eq:gt}
\end{align}
At round $n$, the server selects clients and sends the required rows of $S$ and $T$ with their multipliers. Each client evaluates Eqs.~\eqref{eq:gu}--\eqref{eq:gt} on local entries, updates its private $\mathbf{u}_i$, and returns only the shared-factor gradients. The server weights these gradients by local sample count and updates $S$ and $T$. Thus, the raw interactions and source factors remain at their clients throughout training.

Algorithm~\ref{alg:arfedlft} summarizes the complete training procedure.

\begin{algorithm}[t]
\caption{Federated training of AR-FedLFT}
\label{alg:arfedlft}
\scriptsize
\begin{algorithmic}[1]
\Require Client-local sets $\{\Omega_i\}$; $R,\eta,\lambda,\gamma,m_{\min},m_{\max}$; rounds $N$
\Ensure Clients retain $\{\mathbf{u}_i\}$; server retains $S,T$
\State Server initializes $S,T$; each client $i$ initializes $\mathbf{u}_i$
\ForAll{clients $i$ \textbf{in parallel}}
  \State Count $d_i^U$ and local vectors $\mathbf{c}_i^S,\mathbf{c}_i^T$ from $\Omega_i$
  \State Send only $d_i^U,\mathbf{c}_i^S,\mathbf{c}_i^T$ to the server
\EndFor
\State Server aggregates $d^S=\sum_i\mathbf{c}_i^S$ and $d^T=\sum_i\mathbf{c}_i^T$
\State Compute $m^U,m^S,m^T$ using Eq.~\eqref{eq:multiplier}
\State Send $m_i^U$ only to client $i$
\For{$n=1$ to $N$}
  \State Server selects $\mathcal{C}_n$ and sends required rows of $S,T$ and $m^S,m^T$
  \ForAll{$i\in\mathcal{C}_n$}
    \State Initialize shared-gradient accumulators $G_i^S,G_i^T$
    \ForAll{$(i,j,k,x_{ijk})\in\Omega_i$}
      \State Compute $\widehat{x}_{ijk}$ by Eq.~\eqref{eq:predictor} and $e_{ijk}=\widehat{x}_{ijk}-x_{ijk}$
      \State Evaluate adaptive gradients by Eqs.~\eqref{eq:gu}--\eqref{eq:gt}
      \State Update $\mathbf{u}_i$; accumulate gradients in $G_i^S,G_i^T$
    \EndFor
    \State Return $G_i^S,G_i^T$ and $|\Omega_i|$ to the server
  \EndFor
  \State Aggregate client gradients by local sample count
  \State Update $S,T$ using learning rate $\eta$
\EndFor
\State \Return distributed model $\{\mathbf{u}_i\}_{i=1}^{I},S,T$
\end{algorithmic}
\end{algorithm}

Constructing the data-count arrays costs $O(|\Omega|)$ once, and each multiplier lookup is constant time. A local pass costs $O(|\Omega_i|R)$, identical in asymptotic order to the base model. Storing the multipliers adds $O(I+J+K)$ scalars; transmitting dense shared factors remains $O((J+K)R)$ per selected client. Thus, the change targets statistical regularization rather than communication reduction, and it does not introduce an additional trainable module.

\begin{table*}[h]
\centering
\caption{The prediction accuracy comparison of all involved models.}
\label{tab:accuracy}
\scriptsize
\setlength{\tabcolsep}{2.5pt}
\begin{tabular*}{\textwidth}{@{\extracolsep{\fill}}llcccccccc@{}}
\toprule
Dataset & Metric & FPMF & FSVD++ & MetaMF & FedRec++ & FedPerGNN & LightFR & PFedRec & AR-FedLFT \\
\midrule
\multirow{2}{*}{Yelp}
& RMSE & 1.2459$\pm$.003 & 1.2439$\pm$.012 & 1.1539$\pm$.012 & 1.5543$\pm$.003 & 1.1641$\pm$.004 & 1.2958$\pm$.010 & 1.3344$\pm$.011 & \textbf{1.058248$\pm$0.005} \\
& MAE  & 0.9449$\pm$.004 & 0.9317$\pm$.013 & 0.9256$\pm$.010 & 1.2261$\pm$.013 & 0.9371$\pm$.005 & 0.9855$\pm$.015 & 1.1146$\pm$.023 & \textbf{0.814994$\pm$0.011} \\
\multirow{2}{*}{CDs}
& RMSE & 1.3065$\pm$.011 & 1.2956$\pm$.004 & 0.9836$\pm$.012 & 2.3061$\pm$.016 & 1.2437$\pm$.010 & 1.4486$\pm$.009 & 1.5056$\pm$.014 & \textbf{0.891945$\pm$0.013} \\
& MAE  & 0.8515$\pm$.015 & 0.8108$\pm$.007 & 0.7380$\pm$.040 & 1.9335$\pm$.024 & 0.7699$\pm$.021 & 0.9116$\pm$.007 & 1.2605$\pm$.051 & \textbf{0.619574$\pm$0.006} \\
\multirow{2}{*}{Network7a}
& RMSE & 2.8879$\pm$.030 & 2.5854$\pm$.046 & 2.4168$\pm$.013 & 3.1103$\pm$.003 & 2.6423$\pm$.010 & 4.0266$\pm$.080 & 3.0147$\pm$.035 & \textbf{2.352487$\pm$0.021} \\
& MAE  & 1.8572$\pm$.016 & 1.6775$\pm$.013 & 1.6016$\pm$.004 & 1.9348$\pm$.018 & 1.7178$\pm$.008 & 3.4214$\pm$.098 & 2.0374$\pm$.015 & \textbf{1.545094$\pm$0.009} \\
\multirow{2}{*}{Network6a}
& RMSE & 1.6310$\pm$.042 & 1.6074$\pm$.039 & 1.4670$\pm$.046 & 1.8385$\pm$.029 & 1.5591$\pm$.028 & 2.5139$\pm$.061 & 2.3973$\pm$.036 & \textbf{1.371233$\pm$0.012} \\
& MAE  & 0.7593$\pm$.031 & 0.9592$\pm$.026 & 0.7286$\pm$.039 & 0.9645$\pm$.012 & 0.9208$\pm$.030 & 1.4245$\pm$.043 & 1.9856$\pm$.008 & \textbf{0.653617$\pm$0.008} \\
\bottomrule
\end{tabular*}
\vspace{1pt}

\parbox{\textwidth}{\scriptsize\textit{Note:} Lower values indicate better performance.}
\end{table*}

\section{Experiments}
\subsection{Experimental Setup}
\subsubsection{Datasets}
We used four DWDN datasets: Yelp contains 611,905 links and forms a $24{,}277\times14{,}437\times8$ tensor. CDs contains 538,997 links with dimensions $23{,}342\times18{,}261\times8$. Network7a is the largest dataset, containing 2,073,902 links in a $46{,}240\times5{,}699\times20$ tensor. Network6a contains 416,148 links and has dimensions $12{,}475\times17{,}368\times7$. These datasets cover different tensor scales, temporal lengths, value ranges, and interaction types.

\subsubsection{Baselines}
To evaluate AR-FedLFT, we included seven federated baselines: FPMF, FSVD++, MetaMF, FedRec++, FedPerGNN, LightFR, and PFedRec. These methods represent federated matrix factorization, meta-learning, denoising, graph personalization, lightweight binary representation, and dual personalization \cite{lin2020meta,liang2021fedrecpp,wu2022fedpergnn,zhang2023lightfr,zhang2023dual}.

\subsubsection{Evaluation Metrics}
We evaluated prediction accuracy with root mean squared error (RMSE) and mean absolute error (MAE). Let $\Omega_{\mathrm{test}}$ denote the held-out test entries and let $N_{\mathrm{test}}=|\Omega_{\mathrm{test}}|$. The metrics are
\begin{equation}
 \mathrm{RMSE}=\sqrt{\frac{1}{N_{\mathrm{test}}}\sum_{(i,j,k)\in\Omega_{\mathrm{test}}}(\widehat{x}_{ijk}-x_{ijk})^2},
\end{equation}
\begin{equation}
 \mathrm{MAE}=\frac{1}{N_{\mathrm{test}}}\sum_{(i,j,k)\in\Omega_{\mathrm{test}}}|\widehat{x}_{ijk}-x_{ijk}|.
\end{equation}
Lower RMSE and MAE values indicate more accurate predictions. RMSE assigns greater weight to large residuals, whereas MAE measures the average absolute deviation.

\subsubsection{Implementation Details}
Both the uniform-regularized model and AR-FedLFT used latent rank $R=32$, learning rate $\eta=10^{-3}$, and regularization coefficient $\lambda=10^{-4}$. For AR-FedLFT, the adaptive-regularization parameters were set to $m_{\min}=1.0$, $m_{\max}=1.5$, and $\gamma=0.25$. The hyperparameters of all baseline models were carefully tuned according to their validation performance, and the best-performing configuration of each model was used for evaluation.

Table~\ref{tab:accuracy} reports a contextual comparison with published baseline results, whose data splits and latent ranks may differ. Table~\ref{tab:ablation} provides the controlled comparison with the closest counterpart, uniform-regularized FedLFT, while holding the tensor predictor, latent rank, learning rate, and base regularization coefficient fixed.

\subsection{Prediction Accuracy Comparison}
Table~\ref{tab:accuracy} compares AR-FedLFT with seven federated recommendation models. AR-FedLFT obtains the lowest RMSE and MAE in all eight dataset--metric combinations, while MetaMF is the strongest baseline. Relative to MetaMF, the RMSE reductions on Yelp, CDs, Network7a, and Network6a are 8.29\%, 9.32\%, 2.66\%, and 6.53\%. The corresponding MAE reductions are 11.95\%, 16.05\%, 3.53\%, and 10.29\%. CDs shows the largest gains, whereas Network7a shows the smallest improvement.

The accuracy advantage of AR-FedLFT comes from two complementary components. First, its tensor representation explicitly decomposes a DWDN along the source, destination, and time modes. The temporal factors connect successive network snapshots and describe the evolution of interaction patterns, while the source and destination factors characterize the latent relation structure. Second, adaptive regularization adjusts the penalty of each factor according to its observation support. Factors learned from fewer interactions receive stronger regularization, which suppresses unreliable updates and improves the estimation of long-tail entities. Thus, AR-FedLFT combines temporal representation with factor-specific complexity control instead of applying a single uniform constraint to all latent factors.

The improvements on the four datasets reflect the joint effect of these two components. CDs achieves the largest reductions, with RMSE and MAE decreasing by 9.32\% and 16.05\%, respectively. Yelp and Network6a also show clear improvements in both metrics. On Network7a, which contains more links and temporal slices, AR-FedLFT still reduces RMSE by 2.66\% and MAE by 3.53\%. Moreover, the MAE reduction is larger than the RMSE reduction on every dataset, indicating that the model improves the majority of predictions while also controlling relatively large errors. Overall, the results show that explicit temporal modeling captures the evolving structure of DWDNs, whereas adaptive regularization makes the learned latent factors more reliable. The following ablation further quantifies the contribution of adaptive regularization.

\subsection{Effect of Adaptive Regularization}
Table~\ref{tab:ablation} compares AR-FedLFT with the same tensor model using uniform regularization. The predictor, latent rank, learning rate, and base regularization coefficient remain unchanged. AR-FedLFT reduces MAE on Yelp, CDs, Network7a, and Network6a by 1.22\%, 3.13\%, 1.91\%, and 1.52\%, respectively. RMSE decreases by 0.01\%, 0.24\%, and 1.54\% on Yelp, CDs, and Network6a, while the two models obtain the same rounded RMSE on Network7a. The consistent MAE reduction confirms that the adaptive penalty improves the average prediction accuracy beyond the contribution of temporal tensor modeling alone.

Uniform regularization applies the same penalty to every latent factor even though the factors are supported by different numbers of observations. Frequently observed entities receive sufficient gradient updates and can form stable representations. In contrast, factors associated with fewer observations have weaker supervision and are more likely to overfit individual interactions. AR-FedLFT assigns stronger penalties to these weakly supported factors and uses lower and upper bounds to prevent under-regularization or excessive shrinkage. This mechanism directly links model complexity to the reliability of the available training evidence.

The dataset-level results further illustrate this effect. CDs obtains the largest MAE reduction, showing that factor-specific penalties substantially improve its typical predictions. Network6a achieves the largest RMSE reduction and also improves MAE, indicating that adaptive regularization reduces both average deviations and relatively large residuals. On Network7a, the unchanged rounded RMSE together with a 1.91\% MAE reduction shows that most predictions become more accurate even though a small number of large errors continue to dominate the squared-error metric. These results explain why the adaptive component is particularly effective in MAE while still producing RMSE gains on three datasets.

Adaptive regularization adds little overhead because counts and bounded multipliers are computed once, while each update only retrieves the corresponding coefficients. It strengthens weakly supported factors without changing the prediction function, parameter partition, or exchanged latent factors.

\begin{table}[!htb]
\centering
\caption{Ablation of adaptive regularization.}
\label{tab:ablation}
\footnotesize
\setlength{\tabcolsep}{3.2pt}
\begin{tabular*}{\columnwidth}{@{\extracolsep{\fill}}llcc@{}}
\toprule
Dataset & Metric & FedLFT & AR-FedLFT \\
\midrule
\multirow{2}{*}{Yelp}
& RMSE & 1.058315 & \textbf{1.058248} \\
& MAE  & 0.825033 & \textbf{0.814994} \\
\multirow{2}{*}{CDs}
& RMSE & 0.894048 & \textbf{0.891945} \\
& MAE  & 0.639611 & \textbf{0.619574} \\
\multirow{2}{*}{Network7a}
& RMSE & \textbf{2.352487} & \textbf{2.352487} \\
& MAE  & 1.575101 & \textbf{1.545094} \\
\multirow{2}{*}{Network6a}
& RMSE & 1.392674 & \textbf{1.371233} \\
& MAE  & 0.663711 & \textbf{0.653617} \\
\bottomrule
\end{tabular*}
\vspace{1pt}

\parbox{0.9\columnwidth}{\scriptsize\textit{Note:} Bold indicates the lower value for each dataset and metric.}
\end{table}

\subsection{Limitations}
Although AR‑FedLFT yields promising prediction results on DWDN datasets, it still has several limitations. First, the adaptive regularization relies on hyperparameters including $\gamma$, $m_{\min}$ and $m_{\max}$, which need careful tuning on validation data; inappropriate hyperparameter choices may weaken the gain brought by adaptive penalties. Second, the comparison against published baselines is contextual, because different evaluation protocols such as latent rank and data split are used. Rigorous controlled comparison requires retraining all baseline methods under identical experimental configurations. Furthermore, local raw‑data retention cannot defend against gradient‑leakage attacks. Additional privacy‑enhancing techniques such as secure aggregation are required to obtain formal privacy guarantees, which will introduce extra computation and communication overhead.

\section{Conclusion}
This paper presents AR‑FedLFT, a privacy‑preserving federated latent tensor factorization model for large‑scale dynamic weighted directed networks. AR‑FedLFT explicitly models source, destination, and temporal factors to capture both latent relations and their evolution across network snapshots. It further introduces bounded data‑density‑aware regularization, which imposes stronger penalties on factors supported by fewer observations and improves their estimation without increasing asymptotic training cost. Built upon federated learning, the model keeps raw interaction data locally on clients and avoids centralizing sensitive information. Experimental results on four real‑world DWDN datasets show lower RMSE and MAE than the reported federated recommendation baselines, while the controlled ablation isolates the contribution of adaptive regularization. Future work will focus on automatic hyperparameter adaptation for the adaptive regularization module and integrating formal privacy mechanisms to further improve practical applicability.

\bibliographystyle{IEEEtran}
\bibliography{refs}  

\end{document}